\documentclass[10pt,a4paper]{article}
\usepackage[T1]{fontenc}
\usepackage{lmodern}
\usepackage[left=0.85in,right=0.85in,top=0.68in,bottom=0.68in]{geometry}
\usepackage{amsmath,amssymb}
\usepackage{graphicx}
\usepackage{booktabs,tabularx,array}
\usepackage{microtype}
\usepackage{xurl}
\usepackage[hidelinks]{hyperref}
\hypersetup{pdftitle={KissChess: Two Paths to Victory},pdfauthor={Kostas Chalkias, Georgios Kryptos Chalkias, and Philippos Chalkias},pdfkeywords={chess variants, dual-objective games, serendipitous game design, AI-assisted game analysis, dynamic piece mobility, material-independent victory, checkmate, kissmate}}
\usepackage{caption}
\title{\textbf{KissChess: Two Paths to Victory}}
\author{Kostas Chalkias, Georgios Kryptos Chalkias, and Philippos Chalkias\\[3pt]\normalsize KCH Research Group}
\date{30 December 2026}
\begin{document}
\maketitle
\begin{abstract}
KissChess is a chess variant in which the initial positions of the queens are exchanged, the queens are non-capturing and invulnerable, and a queen's mobility depends on its distance from the opposing king. In addition to ordinary checkmate, a player wins by legally reuniting their own king and queen on adjacent squares, an outcome called \emph{Kissmate}. This paper specifies the original rules and a relaxed alternative for entry into captivity, and reports a preliminary computational study of 4,300 games (2,150 matched pairs) using a fixed-depth alpha--beta engine. Under the original rules, 80.33\% of games ended in Kissmate, 6.47\% in checkmate, and 13.21\% in draws; White scored 48.93\%, counting a draw as half a point. The relaxed rule produced 79.58\% Kissmates, 6.05\% checkmates, and 14.37\% draws. We position the game relative to Chivalry, Kiss the Queen, and other related variants, and discuss its strategic mechanisms in light of published game-balance research. In a separate analysis of 48 higher-budget games, we exhaustively tested the final three plies of each decisive game. In 15 of 47 endings, the only move guaranteeing victory within that horizon was neither a capture nor a check. Exhaustive enumeration establishes a minimum decisive game length of five plies, achieved by a three-move knight checkmate (Achilles Mate). The self-play results do not establish game-theoretic balance or superiority over classical chess.
\end{abstract}

\section{Introduction}
Classical chess has a single positional victory objective: checkmate. Changing the objectives, mobility, or initial arrangement of its pieces can substantially change strategic incentives without changing the underlying board. King of the Hill, for example, retains checkmate and introduces an additional win condition based on the king occupying the center \cite{koth}. Computational studies of chess variants have used self-play to investigate how individual rule changes affect balance, decisiveness, and piece value \cite{tomasev2020}.

KissChess takes a different approach: each player must defend their own king while preventing the return of the opposing queen, and may win either by attacking the opposing king or by reuniting their own royal pieces. Kostas Chalkias, then affiliated with the University of Macedonia, presented the game on Valentine's Day, 14 February 2013 \cite{chalkias2013}, inspired by the stories of Odysseus's return to Penelope and Helen of Troy. The rules use a standard chess set and keep the ordinary initial arrangement except for exchanging the two queens. The original rule sheet also records that the design arose from a software bug.

\paragraph{Name and historical parallel.} The name \emph{KissChess} restores the original 2013 title, \emph{Kiss Chess}, with a single-word spelling. An earlier draft used \emph{Penelope Chess} in reference to the reunion of Penelope and Odysseus. A striking historical parallel is the ancient Game of Penelope described by Apion: the suitors aimed their gaming pieces at a central pebble symbolizing the queen, and sought to move it a second time without contacting the other pieces \cite{vespaPenelope}. This is a thematic and mechanical analogy discovered during manuscript preparation, not a claim that the ancient game was a source for the 2013 design. The term \emph{Kissmate} is retained for the reunion victory.

This note provides an operational specification of the original and relaxed captivity rules, positions the design in the literature on chess variants, and reports reproducible preliminary self-play, including a victory despite a substantial material deficit. The companion browser-based game is available on the KissChess website \cite{kissWebsite2026}. We implemented six computer opponents at fixed difficulty levels, from Beginner to Elite, and an adaptive agent called Wizard. Wizard adjusts its play in response to the moves and recent results of each player, with the aim of keeping games competitive across a wide range of skill levels.

\section{Rules of KissChess}\label{sec:rules}
\subsection{Starting position and peaceful queens}
\begin{figure}[htbp]
\centering
\includegraphics[width=.94\linewidth]{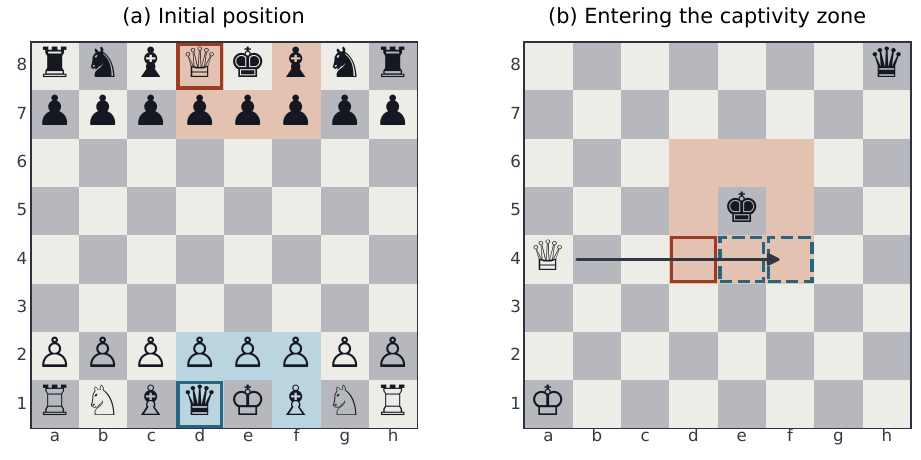}
\caption{(a) The queens exchange starting squares but not allegiance; the shaded regions are the two kings' geometric neighborhoods. (b) White queen a4 may move along an empty horizontal ray toward the neighborhood of Black king e5. The original rule forces the queen to stop on d4 if it enters the region. The relaxed rule also permits e4 and f4 (dashed outlines), but not g4.}
\label{fig:rules}
\end{figure}

The game is played on the standard $8\times 8$ board, with White moving first. The White queen begins on d8 and the Black queen on d1, retaining their original allegiance (Figure~\ref{fig:rules}a). All other pieces occupy their normal starting squares. Each player always has exactly one queen.

Queens traverse unobstructed horizontal, vertical, or diagonal rays as in classical chess, subject to the captivity constraint below. However, a queen cannot capture, cannot be captured, and does not attack any square, including the opposing king. Its square is occupied and blocks other pieces' sliding paths. Kings may neither occupy nor capture either queen. All other pieces move and attack according to classical chess, subject to these exceptions. Castling and en passant are retained. Pawns promote to a rook, bishop, or knight, but not a queen.

\subsection{Dynamic captivity}
Represent squares by coordinates $x=(f,r)\in\{1,\ldots,8\}^2$. Define Chebyshev distance and the king's geometric neighborhood by
\begin{equation}
d_\infty(x,y)=\max\{|f_x-f_y|,|r_x-r_y|\},\qquad
Z(k)=\{x:d_\infty(x,k)=1\}.
\label{eq:zone}
\end{equation}
For color $c\in\{W,B\}$, let $k_c$ and $q_c$ denote its king and queen squares and $\bar c$ the other color. Queen $c$ is \emph{captive} exactly when $q_c\in Z(k_{\bar c})$; otherwise it is \emph{free}. The neighborhood is geometric, not the set of legal king destinations: its definition is independent of square occupancy or attacks. Captivity is recomputed from the current board after every move; there is no separate capture flag.

\begin{figure}[!htbp]
\centering
\begin{minipage}[c]{.42\linewidth}
\centering
\includegraphics[width=.98\linewidth]{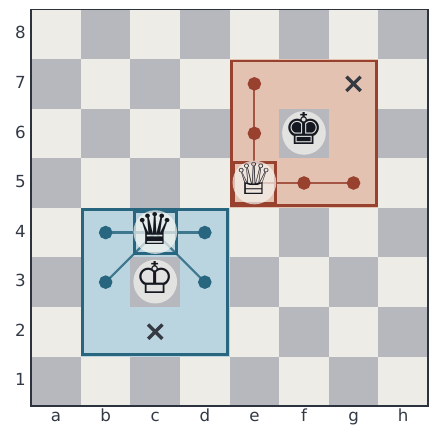}
\end{minipage}\hfill
\begin{minipage}[c]{.54\linewidth}
\raggedright
\small
\textbf{White queen on e5 (corner of Black king's zone).} Legal destinations: e6, e7, f5, g5. The queen can move one or two squares along either vacant orthogonal edge. The diagonal to g7 is blocked by the Black king on f6.\par\medskip
\textbf{Black queen on c4 (edge of White king's zone).} Legal destinations: b4, d4, b3, d3. The last two are one-square diagonal moves. The White king on c3 blocks the vertical path to c2.\par\medskip
Both queens remain captive after any of these moves.
\end{minipage}
\caption{Legal movement with both queens captive. Shaded squares show the geometric captivity zones of the Black king (upper right) and White king (lower left). Dots mark all legal destinations for each queen if its side is to move. Crosses mark squares unreachable because an enemy king blocks the ray. No queen can leave its zone by its own move. The four-piece position is illustrative; the moves were verified with the accompanying engine under both entry rules.}
\label{fig:captivity}
\end{figure}

Consider a candidate queen move along a ray $x_0=q_c,x_1,\ldots,x_t$, $t\geq1$. Every traversed square $x_i$ ($1\leq i\leq t$) must lie on the board and be vacant. The original rule, termed \emph{First Square}, imposes the following additional constraints:
\begin{itemize}
\setlength\itemsep{1pt}
\item If $x_0\in Z(k_{\bar c})$, then $x_i\in Z(k_{\bar c})$ for every $i=1,\ldots,t$.
\item If $x_0\notin Z(k_{\bar c})$, the move may remain entirely outside the zone, or terminate on the first square of the ray in the zone. Formally, if $j=\min\{i\geq1:x_i\in Z(k_{\bar c})\}$ exists on the path, then $t=j$.
\end{itemize}
A free queen cannot pass through the opposing king's neighborhood without becoming captive. A captive queen can move at most two squares along an unobstructed orthogonal edge of the neighborhood, or one square diagonally. A two-square diagonal would cross the opposing king, which is an occupied square. Captivity restricts movement but never removes the queen from the board. If the opposing king moves away so that the queen is no longer in its neighborhood, the queen becomes free. A king can subsequently recapture a queen by moving adjacent to it. Figure~\ref{fig:captivity} illustrates legal movement when both queens are captive; these destinations are identical under First Square and Continuous entry.

\subsection{Legality and terminal outcomes}
A legal move must obey the preceding movement constraints and leave its own king not in check; queen attacks are excluded from the check predicate. Ordinary chess castling restrictions still apply. The game has two winning conditions:
\begin{enumerate}
\setlength\itemsep{1pt}
\item \textbf{Checkmate:} after a legal move, the opposing king is in check and the opposing player has no legal reply.
\item \textbf{Kissmate:} after a legal move by color $c$, the resulting board satisfies
\begin{equation}
d_\infty(k_c,q_c)=1.
\label{eq:kissmate}
\end{equation}
Either the king or the queen may initiate this reunion. The queen need not be free at the moment of victory. Only the resulting board counts, not intermediate squares along a queen's ray.
\end{enumerate}
A move satisfying both win conditions is recorded as Kissmate, consistent with the experimental implementation. Both are equally decisive. Stalemate, repetition, the move-count rule, and other draw procedures inherit their ordinary chess meaning \cite{fide2023}, except that a dead position must exclude \emph{both} winning routes for both players. Classical insufficient-material shortcuts should not be assumed valid. The simulation adopts an explicitly simplified draw convention (Section~\ref{sec:method}).

\section{Alternative rule: continuous entry}
The \emph{Continuous} alternative differs only in the handling of an initially free queen entering the opposing king's neighborhood. Let $j$ be the first path index within that neighborhood, as above. Instead of requiring $t=j$, Continuous permits $t\geq j$ provided $x_i\in Z(k_{\bar c})$ for every $i=j,\ldots,t$. Occupancy and king safety constraints still apply. Neither rule allows a captive queen to leave the region through its own movement.

For any fixed position $s$, the set of moves satisfying the movement and king-safety constraints under First Square is a subset of the corresponding set under Continuous. This follows directly: a move that stops upon entry is also permitted by Continuous, while all other movement rules are identical. In some positions the inclusion is strict, as Figure~\ref{fig:rules}b illustrates. The additional moves may change the availability of checkmate or stalemate, and the inclusion does not imply a higher game-theoretic value for either player because both receive the same relaxation.

\section{Related chess variants}\label{sec:related}

Several earlier games share individual design elements with KissChess. Two are especially close. Michael Simpson's \emph{Chivalry}, described in 1991 \cite{simpson1991} and later in \emph{Abstract Games} \cite{chivalry2001}, also starts with the queens exchanged. Its princess moves one square at a time; the enemy gaoler can capture and relocate her to an arbitrary vacant square. The original objective is reaching the princess's home queen square; the 2001 account instead permits any square on her home rank. The gaoler is a capturable piece rather than an orthodox royal king. The 2001 account also notes repetition during recapture attempts and proposes a temporary movement restriction. Chivalry was itself inspired by Jetan \cite{chivalry2001}.

Vassily Ivanchuk's \emph{Kiss the Queen} (2009) makes the queen a second royal piece, disallows promotion to queens, and grants an immediate win for approaching an insufficiently protected \emph{opposing} queen, subject to special rules \cite{ivanchuk2009}. Despite the April 1 publication date, ChessBase subsequently confirmed that the rules were genuine \cite{ivanchukconfirm2009}. Unlike KissChess, Ivanchuk's queens retain their ordinary capture powers and initial positions, and an attack on a queen can itself impose a check obligation.

Table~\ref{tab:variants} places these games alongside other related mechanics. The list is selective, not an exhaustive priority survey. KissChess is distinguished from the listed games by its combination of exchanged, permanently non-capturing queens; a reversible, king-centered movement zone; and a moving friendly-reunion target or conventional checkmate.

\begin{table}[htbp]
\centering
\small
\caption{Selected related designs, grouped by the feature they share with KissChess.}
\label{tab:variants}
\begin{tabularx}{\linewidth}{@{}>{\raggedright\arraybackslash}p{.21\linewidth}>{\raggedright\arraybackslash}X>{\raggedright\arraybackslash}X@{}}
\toprule
Variant & Related mechanism & Distinction from KissChess \\
\midrule
Chivalry \cite{simpson1991,chivalry2001} & Exchanged queens; rescue objective; enemy jailer. & Fixed home destination; one-step princess; capture and relocation. \\[2pt]
Kiss the Queen \cite{ivanchuk2009} & Royal queen and adjacency-based victory; no queen promotion. & Approach the opposing queen; queens retain attacks and captures. \\[2pt]
King of the Hill \cite{koth} & Legal positional win or checkmate. & Fixed central squares rather than a moving friendly piece. \\[2pt]
Three-Check \cite{threecheck} & A second way to win while retaining checkmate. & Accumulated checks rather than spatial reunion. \\[2pt]
Racing Kings \cite{racingkings} & Positional race involving king mobility. & Fixed final rank; checks forbidden. \\[2pt]
Ultima (Baroque Chess) \cite{ultima} & An immobilizer restricts adjacent enemies. & Fully freezes affected pieces; distinct capture rules. \\[2pt]
Madrasi \cite{madrasi} & Conditional paralysis and release. & Same-type enemy attacks, rather than a king-centered zone. \\[2pt]
Hostage Chess \cite{hostage} & Captive pieces can return to play. & Pieces are taken off-board and released by exchange; no reunion win. \\[2pt]
Crazyhouse \cite{crazyhouse2020} & Captured pieces return to play, changing tactics and material. & Drops add moves and pieces can change sides; no special royal reunion. \\
\bottomrule
\end{tabularx}
\end{table}

\section{Preliminary computational study}\label{sec:method}
\paragraph{Experimental protocol.}
A standalone C++17 engine generates legal moves and plays fixed-depth negamax with alpha--beta pruning. Three symmetric evaluation profiles trade conventional material (pawn 100, knight 315, bishop 325, rook 500; queens assigned no conventional capture value) against king--queen proximity, release from captivity, king activity, and simple positional bonuses. At the root, deterministic move-specific score perturbations of up to 12 evaluation units diversify games; the same position, seed, and move receive the same perturbation in both rule sets.

The 2,150 matched pairs comprise 1,000 pairs at depth 2, 1,000 at depth 3, and 150 at depth 4 (depth measured in plies). In each pair, both versions start from the original setup, use the same seed, evaluation profile, and search depth, and use identical settings for both colors. The profile cycles through the three configurations; this is a matched rule comparison, not a head-to-head match between engines. The seeds and build commands are included with the data.

\paragraph{Adjudication.}
The experiment terminates after a win, stalemate, the third occurrence of an equivalent position, or 100 consecutive plies without a pawn move or capture. The last two conditions are enforced automatically rather than requiring player claims. Position equivalence includes board arrangement, side to move, castling rights, and legally available en passant. A 240-ply computational cap is used and kept separate from draws; no game reached it. The implementation does not search for repetitions inside the minimax tree and does not implement exact dead-position detection or clocks.

\paragraph{Results.}
Table~\ref{tab:overall} summarizes all recorded outcomes; Table~\ref{tab:depth} separates the draw rate by search depth. Both rule sets produced mostly Kissmates, and all draws were by threefold repetition. Counting a win as one point and a draw as half a point, the observed White scores were close to 50\%. The data do not establish the absence of an inherent first-mover advantage.

\begin{table}[htbp]
\centering
\caption{Outcomes pooled across depths, $n=2{,}150$ games per rule set. Percentages use all games as denominator.}
\label{tab:overall}
\begin{tabular}{lrr}
\toprule
Metric & First Square & Continuous \\
\midrule
Kissmate & 1,727 (80.33\%) & 1,711 (79.58\%) \\
Checkmate & 139 (6.47\%) & 130 (6.05\%) \\
Draw & 284 (13.21\%) & 309 (14.37\%) \\
Decisive games & 1,866 (86.79\%) & 1,841 (85.63\%) \\
White wins & 910 (42.33\%) & 902 (41.95\%) \\
Black wins & 956 (44.47\%) & 939 (43.67\%) \\
White score (incl. half draws) & 48.93\% & 49.14\% \\
Mean game length (plies / 2) & 22.62 & 22.78 \\
\bottomrule
\end{tabular}
\end{table}

\begin{table}[htbp]
\centering
\caption{Draw rate by engine search depth. The depth-4 sample is smaller and the relationship between depth and draws is non-monotonic.}
\label{tab:depth}
\begin{tabular}{rrrr}
\toprule
Depth (plies) & Pairs & First Square & Continuous \\
\midrule
2 & 1,000 & 227 (22.7\%) & 242 (24.2\%) \\
3 & 1,000 & 40 (4.0\%) & 40 (4.0\%) \\
4 & 150   & 17 (11.3\%) & 27 (18.0\%) \\
\bottomrule
\end{tabular}
\end{table}

The difference in decisive-game rate (Continuous minus First Square) is $-1.16$ percentage points, with an exploratory 95\% percentile interval of $[-2.00,-0.37]$ percentage points from 3,000 bootstrap resamples of matched pairs. This interval quantifies variation within the simulated setting, not uncertainty over stronger or human play. Extended moves were available in 1,088 (50.6\%) of Continuous games and actually chosen in 235 (10.9\%). The paired move-sequence hashes differ in 504 (23.4\%) pairs; recorded outcome or winning color differs in 246 (11.4\%) pairs. Thus the extra legal moves sometimes affect play, but this experiment provides no compelling reason to replace the simpler original entry rule.

\paragraph{Higher-budget pilot.}
A separate 16-game pilot (eight matched seeds) uses the playable implementation's iterative-deepening $\alpha$--$\beta$ engine, with transposition tables, quiescence search, repetition-aware search, and a 230,000-node limit per move (maximum nominal depth ten). The wall-clock cap is disabled; the first twelve plies use seeded near-best move sampling. First Square yields eight Kissmates (three White wins); Continuous yields seven Kissmates and one checkmate (four White wins). No pilot game is drawn. Mean game lengths are 38.19 and 41.88 full moves, respectively, and the mean completed search depths are 5.60 and 5.83 plies. Three of the sixteen winners are materially behind at termination, by six, four, and three pawn-equivalents. These observations extend the examples beyond the first engine, but the pilot is much too small for inference on draw rates or color balance. The next analysis uses a checkpoint of a planned 1,000-game campaign. We report only completed pairs and do not add the pilot twice. Code and records for the fixed pilot are supplied in \texttt{anc/expert\_pilot}.

\subsection{Which moves preserve a forced win?}\label{sec:audit}
The final move alone can give a misleading account of a loss. A player may appear to take a rook at the expense of an immediate Kissmate when every other legal reply also loses. We therefore ask a narrower, testable question: three plies before a recorded victory, which moves still guarantee a win by the end of those three plies?

\paragraph{Sample and verification.}
We take the first 24 complete seed pairs (2026122301--2026122324) from the unfinished Expert campaign, including the eight pilot pairs above. The search settings are unchanged. We replayed all 3,835 plies, checking legality, piece placement, material counts and terminal results. Of 48 games, 44 ended in Kissmate, three in checkmate and one in repetition. In 16 of the 47 decisive games the winner finished behind in conventional material ($P=1$, $N=B=3$, $R=5$). This comparison excludes the invulnerable queens. A final deficit alone does not establish that the winner deliberately sacrificed material.

\paragraph{Counterfactual test.}
For each decisive game we return to the position with three plies remaining. We test every legal first move. It qualifies if it wins immediately or if, after \emph{every} legal reply, the mover has at least one immediate win by either objective. A draw stops that branch. We carry the actual game history into the test for repetition and the halfmove clock. The winning continuation may depend on the reply. This bounded test uses the move generator and terminal rules directly, without the engine's evaluation scores.

\begin{table}[htbp]
\centering\small
\caption{Expert endings by entry rule. Each count refers to game records, so paired games may reach the same position. The last two rows condition on the availability of the indicated move type and may overlap.}
\label{tab:audit}
\begin{tabular}{@{}lrrr@{}}
\toprule
Observation & First Square & Continuous & Combined\\
\midrule
Recorded move forced victory within three plies & 23/23 & 24/24 & 47/47\\
Only one legal move did so & 13/23 & 12/24 & 25/47\\
Only one did so, and it neither captured nor checked & 8/23 & 7/24 & 15/47\\
Captures available, none forced victory in time & 13/16 & 10/17 & 23/33\\
Checks available, none forced victory in time & 13/15 & 12/18 & 25/33\\
\bottomrule
\end{tabular}
\end{table}

The recorded move passed the test in every case. Consequently, no defender could have avoided immediate defeat by changing only the penultimate move. In 15 games, searching only checks and captures at the initial position of the test would have missed the sole short win. This is a concrete reason to include quiet reunion threats when selecting tactical candidates. Other moves could still win over a longer horizon. Because we selected positions by their distance from a known win, these counts cannot estimate how often a player misses a win during ordinary play.

\begin{figure}[htbp]
\centering
\includegraphics[width=.95\linewidth]{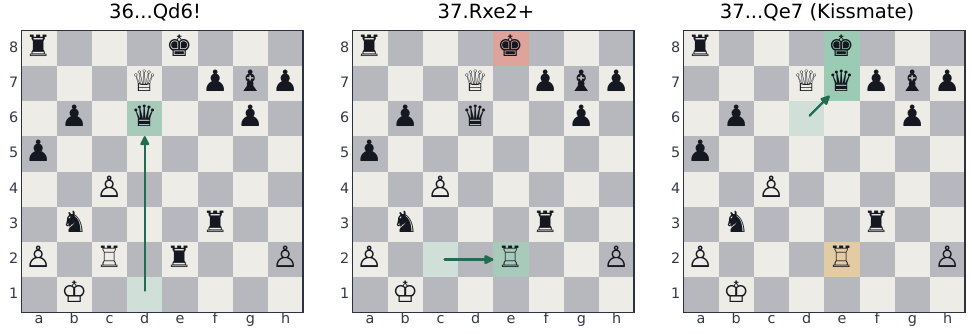}
\caption{First Square, seed 2026122306. Black to move after 36.Kb1. The three panels show the moves that followed. White's rook on e2 (gold, right) attacks e7, but the Black queen may legally interpose there and reunite with the king.}
\label{fig:interpose}
\end{figure}

\paragraph{When a check helps the opponent.}
In Figure~\ref{fig:interpose}, Black has 60 legal moves, including two rook captures and a knight check. Only 36...Qd6 forces victory within three plies. Each of White's 13 replies allows an immediate win. The recorded 37.Rxe2+ takes a rook and checks along the e-file. Black answers 37...Qe7, simultaneously blocking the check and ending the game. A reviewer who marks 37.Rxe2+ as the decisive mistake misses the earlier threat. To find a possible improvement for White, the analysis must begin before 36...Qd6.

\paragraph{Three practical tests for a position.}
These are lessons from engine play. Their prevalence as human errors remains unmeasured.
\begin{enumerate}
\item \textbf{Can the king complete the reunion?} Of 44 Kissmates, 29 ended with a queen move and 15 with a king move. In 13 the winning queen was still captive immediately before the final move. Guarding only the queen's escape routes can leave a legal king approach.
\item \textbf{Is the destination occupied or merely attacked?} In 16 of the 29 queen finishes, the destination was attacked by an opposing piece after the move. An attack alone cannot exclude a peaceful queen. Occupying a landing square or obstructing a ray can do so. The moving side must still keep its king safe.
\item \textbf{What does a forcing move actually prevent?} In six of the 44 reunions the winner began the final turn in check. Before relying on a check to gain time, look for a legal king escape or queen interposition that wins immediately. Before accepting material, test both sides' reunion routes and the conventional mating threats.
\end{enumerate}

\subsection{Browser agents and adaptive play}\label{sec:agents}
The browser implementation separates the rules engine from the choice of move. Beginner, Easy, Medium, Hard, Expert and Elite provide fixed settings. The labels describe difficulty within KissChess and have no established correspondence to chess titles or Elo ratings. The following development tests use different search limits from the research experiments and are excluded from their totals.

\paragraph{Search effort and playing strength.}
In a development match, Elite and Expert exchanged colors from matched four-ply openings under both entry rules. With 6,500 nodes per move for each engine, Elite won three games and five reached the 80-ply limit. With 32,500 nodes for Elite and 6,500 for Expert, Elite won eleven games and one reached the 100-ply limit. Expert won none in either run. The unfinished games are censored, not draws. Changes in both the search budget and the stopping rule prevent attributing the difference to the algorithm alone. A follow-up should hold openings and stopping rules fixed and report results separately at equal node and equal time budgets.

\paragraph{How Wizard adapts.}
Wizard estimates move quality by comparing the player's chosen move with alternatives evaluated from the same position. If the estimated loss is $\Delta\geq0$ in internal evaluation units, the move score is
\[
 q(\Delta)=\exp\!\left(-\frac{\min(\Delta,2500)}{180}\right).
\]
The estimator skips forced moves, incomplete assessments and positions where the evaluation spread is below 40 units. It gives less credit for a good move when many alternatives are nearly as good. A bounded update combines the observations with recent results. The agent then adjusts its playing level using both the player estimate and the current position. The browser stores a resettable local profile, so different people sharing a device should reset it between users.

\paragraph{Does the estimator distinguish different policies?}
A seeded diagnostic presented Beginner and a search-limited Elite with the same 12 positions per rule. Both moves received scores in 23 of 24 comparisons. Elite scored strictly higher in 8 of 11 assessed First Square positions and all 12 Continuous positions. Mean scores for Beginner and Elite were 0.50 and 0.98 under First Square, and 0.30 and 0.84 under Continuous. The diagnostic measures agreement with an internal evaluator shared with the engine family. It cannot establish that the games feel competitive or that players learn. A human study could compare Wizard with a fixed opponent in randomized order, measuring perceived challenge, rematch decisions and performance on previously unseen reunion puzzles.

\section{Strategic implications and open questions}
\subsection{Is KissChess just a race?}\label{sec:race}

A natural first plan is to count the moves each queen needs to reach her king and back the faster side. This count can be useful when neither player can interfere. Its hidden assumption is that each player will be free to spend every turn on the reunion. A check can take that freedom away. Even the threat of checkmate can make a rook move on the far side of the board more urgent than advancing the queen.

\begin{center}
\includegraphics[width=.98\linewidth]{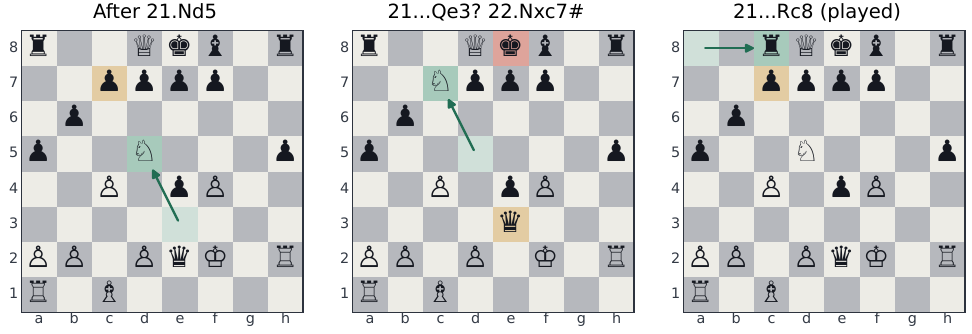}
\captionof{figure}{A race Black cannot afford to run. First Square, seed 2026122301. Left: the knight threatens c7. Center: a legal queen advance allows immediate checkmate. Right: Black instead protects c7 with the rook. Only the right-hand branch was played.}
\label{fig:race}
\end{center}

\paragraph{Why spend a tempo on a rook?}
After 21.Nd5 in Figure~\ref{fig:race}, Black can move the queen from e2 to e3, one rank closer to the Black king on e8. But 21...Qe3? allows 22.Nxc7\#. The knight cannot be blocked, Black's own pieces occupy d7, e7, f7 and f8, and White's invulnerable queen occupies d8. Black instead played 21...Rc8. Now 22.Nxc7+ can be answered by 22...Rxc7. The rook has brought the royal pair no closer together, yet it has kept Black in the game. Black eventually won by Kissmate on move 41. The result records a reunion. The reason Black survived move 22 was a familiar piece of chess calculation.

\paragraph{How often did checks matter in games ending in reunion?}
We revisited all 44 Kissmates in Section~\ref{sec:audit}. We counted a check whenever the side to move began a turn in check, and a forced reply when exactly one legal move remained. To measure exposure to mating threats, we also substituted each legal alternative before the final turn and tested whether the opponent could immediately deliver orthodox checkmate under the variant's rules. We excluded alternatives that already ended the game and required that the recorded move avoided such a mate.

\begin{center}
\small
\begin{tabular}{@{}lrrr@{}}
\toprule
Observation & First Square & Continuous & Total\\
\midrule
Games ending in Kissmate & 22 & 22 & 44\\
Games containing at least one check & 22 & 22 & 44\\
Checks delivered & 111 & 99 & 210\\
Games with at least one forced reply to check & 13 & 9 & 22\\
Games with an alternative allowing mate in one & 22 & 21 & 43\\
\bottomrule
\end{tabular}
\end{center}

The last row counts games, not mistakes. A single poor legal alternative suffices, and longer games offer more opportunities to find one. The test establishes that mating threats were present in the move tree. It cannot tell us whether the engine consciously prioritized them, how often people overlook them, or whether the same frequencies would arise in human play.

\paragraph{When the two objectives interact.}
The strongest objection to a simple race model comes from a position in which the winning condition changes with the defense. After 36...Qd4 in Figure~\ref{fig:dualthreat}, 20 of White's 21 legal replies allow immediate Kissmate. The only exception, 37.Kd5, allows 37...Re5\#. Without the mating threat Black could not guarantee victory on the next move. Conversely, Figure~\ref{fig:interpose} shows why a check need not buy time: the queen can block it and reunite on the same move. The practical question is therefore two-sided: \emph{Which reply does my threat force, and what can my opponent accomplish while answering it?}

\subsection{Material and the route to reunion}
\begin{figure}[htbp]
\centering
\begin{minipage}[c]{.39\linewidth}
\centering
\includegraphics[width=.98\linewidth]{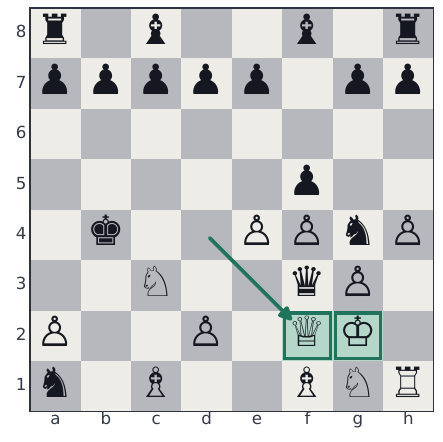}
\end{minipage}\hfill
\begin{minipage}[c]{.56\linewidth}
\raggedright
\small
\textbf{Material-deficit victory.}
In an actual depth-4 Continuous-rule game (seed 20540519, evaluation profile 2), White wins on ply 33 by moving the queen from d4 to f2, adjacent to the White king on g2. White has one fewer rook and two fewer pawns than Black. The same seed and evaluation under First Square resulted in a Black Kissmate on ply 38. The complete paired record is included in the supplementary files.
\end{minipage}
\caption{A concrete example of winning by reunion despite a seven-pawn-equivalent material deficit under the conventional 5/3/3/1 counting scheme. The arrow shows the last move; the highlighted squares contain the reunited royal pieces.}
\label{fig:comeback}
\end{figure}

Material is a means to victory rather than the objective itself. Figure~\ref{fig:comeback} provides a concrete example: acquiring material may yield conventional tactical superiority without adequately defending against the queen's return. Releasing an opposing queen by moving one's king may be locally desirable for king safety yet strategically dangerous. Conversely, a captive queen can sometimes be reunited by advancing its own king. These interacting incentives suggest avenues for strategy, such as opening lines for a peaceful queen, forcing displacement of an opposing king, and evaluating sacrifices in terms of both objectives. Appendix~\ref{app:examples} illustrates an opening trap, a verified dual threat, and forced wins despite substantial material deficits.

\subsection{Qualitative comparison with orthodox chess}

Toma\v{s}ev et al. trained AlphaZero separately on orthodox chess and nine variants, evaluating each under comparable search conditions \cite{tomasev2020,tomasev2022}. Torpedo, Semi-torpedo, No-castling, and Stalemate=win produced more decisive games in their experiments, yet draws became more frequent at longer calculation times. They also found variant-dependent opening diversity and material estimates: additional pawn mobility changed the relative importance of pieces. In particular, greater decisiveness did not necessarily mean greater opening diversity or a smaller first-move advantage. These results motivate the comparison in Table~\ref{tab:qualitative}, which distinguishes rule consequences from hypotheses requiring measurement.

\begin{table}[htbp]
\centering
\small
\caption{Rule-based comparison with orthodox chess and corresponding research questions. Claims about relative empirical performance remain hypotheses.}
\label{tab:qualitative}
\begin{tabularx}{\linewidth}{@{}>{\raggedright\arraybackslash}p{.19\linewidth}>{\raggedright\arraybackslash}X>{\raggedright\arraybackslash}X@{}}
\toprule
Dimension & Orthodox chess & KissChess \\
\midrule
Victory objective & Checkmate as the positional objective. & Checkmate or legal friendly king--queen adjacency; defenses must account for both. \\[2pt]
King activity and safety & King safety is essential; king activity becomes important in endgames. & A king can actively pursue reunion, retain captivity of the enemy queen, or inadvertently release it. \\[2pt]
Material and tactics & Queens can capture, give check, be exchanged or sacrificed; pawns can promote to queens. & A queen has no conventional exchange price but considerable spatial utility; normal pieces may be sacrificed to secure a path or force king displacement. \\[2pt]
Opening preparation & Well-developed theory from the fixed initial setup. & Familiar mobility of most pieces aids transfer, but changed queen occupancy, immunity and goals disrupt conventional forcing lines. Opening entropy remains unmeasured. \\[2pt]
Endgame resources & Some low-material positions are necessarily dead; queen exchanges often simplify play. & Both queens remain; a reunion threat may persist after all other pieces disappear. Whether draws become rarer is empirical. \\[2pt]
First-move initiative & Empirical White advantage depends on playing conditions. & Symmetry of the initial setup does not imply fairness. Measure White score over seeds, strengths and independently trained engines. \\[2pt]
Search and depth & Well-studied legal move tree and strong engines. & Conditional mobility and dual threat evaluation change search; complexity may increase or decrease. No off-board reserves or extra check counter are required. \\
\bottomrule
\end{tabularx}
\end{table}

\paragraph{Reunion pressure, exchanges, and dead positions.}
In contrast to an orthodox queen, a peaceful queen can function as an indestructible blocker of sliding attacks. Its movement can uncover an attack by a friendly piece but cannot give check by itself. A side that is behind in ordinary material can instead exploit the opponent's need to maintain captivity or to block a reunion route. The extra win condition also changes dead-position analysis: consider a board with White king a1 and queen c1, Black king h8 and queen f8, and no other pieces. White's legal Qc1--b1 wins by Kissmate, although neither side possesses any piece capable of giving check in that position. This is a rule-based example, not a claim that every sparse ending is decisive.

\paragraph{Balance, diversity, and cognitive difficulty.}
The AlphaZero study reports orthodox White scores of 51.8\% at approximately one second per move and 50.8\% at one minute per move \cite[Table~2]{tomasev2020}. The shallow KissChess scores (Table~\ref{tab:overall}) are contextual observations, not directly comparable estimates: the engines, search algorithms, budgets, and opening policies differ. Nor do the two goals make KissChess necessarily harder or less drawish, since the capture and move rules also change. The Crazyhouse study of Czech et al. \cite{crazyhouse2020} illustrates how a variant's added legal choices can require specialized search and evaluation; KissChess has no drop mechanism and its branching factor must be measured independently. Following Toma\v{s}ev et al., one can compare entropy of plausible opening lines, legal and effective branching factors, and calibrated piece values under matched play. Following the restricted-agent methodology of Jaffe et al. \cite{jaffe2012}, a useful additional test would pit an engine that disregards reunion pressure or greedily maximizes material against a full-objective engine under equal search budgets. Such tests could distinguish a robust dual-objective strategy from a single exploitable heuristic. Human playtesting is needed to evaluate accessibility, perceived depth, or enjoyment.

\subsection{Limitations and future work}

These preliminary experiments use an evaluator that rewards reunion proximity and shallow search that can miss tactical or defensive sequences, so Kissmate frequency is partly policy-dependent. The reported sample lacks a matched classical-chess control, a systematic human-player corpus, and strong independent opponents. Search depths are unbalanced, sampled positions and play styles are not uniform, and bootstrap intervals do not capture game-theoretic uncertainty. The results do not establish lower draw rates than chess, optimal-play balance, or the absence of a dominant opening.

Future work should use higher-depth or learned evaluators, independently implemented engines, and a color-balanced suite of varied openings; compare against classical chess using matched computational budgets; quantify material-advantage reversals and opening diversity; and examine endgames or candidate forced strategies. Strong self-play methods previously used to assess alternative chess rule sets \cite{tomasev2020} are a natural direction. We also plan to launch KissChess as a smart-contract game with verifiable rule enforcement and outcome adjudication, following the first author's 2024 public post.\footnote{K.~Chalkias (@kostascrypto), X, 2024. \newline\url{https://x.com/kostascrypto/status/1861476282145640491}}

\section{Conclusion}
KissChess retains familiar chess pieces and most classical movement rules while adding dynamic captivity and a second positional victory objective. Earlier variants share rescue, royal adjacency, or immobilization mechanics; the distinctive combination here introduces a moving reunion objective alongside orthodox checkmate. Preliminary matched self-play confirms that the two winning mechanisms coexist and that small changes to queen re-entry affect some game trajectories. All 44 Expert games ending in reunion contained checks, and half contained a check with only one legal reply. The terminal label alone therefore understates the role of king safety. The ending analysis identifies a specific limitation of tactical search restricted to checks and captures: quiet moves can be the sole way to force a short win. First Square remains the proposed default, preserving the original 2013 design. The rules, engine source, and experimental data make the variant a concrete testbed for further investigation of nonstandard objectives in strategic games.

\paragraph{Author contributions and acknowledgments.}
Kostas Chalkias devised the original game. Georgios Kryptos Chalkias and Philippos Chalkias repeatedly helped define special rules and edge cases, including the alternative Continuous entry rule, and played games to collect data separately from the bot-only experiments. The first author warmly thanks his coauthors for their creativity and enthusiasm, and software engineer Filotas Siskos for his support and feedback on the first version in 2013. The authors extend heartfelt thanks to Magnus Carlsen, an inspiration to the first author: meeting him at a racing event in Abu Dhabi in 2024 rekindled their interest in chess.\footnote{Photograph shared by K.~Chalkias (@kostascrypto), X, 2024. \newline\url{https://x.com/kostascrypto/status/1865404569229881601}}

\paragraph{Reproducibility and disclosure.}
The accompanying source-code and reproducibility archive \cite{kissSource2026} contains the C++17 simulator, Python analysis, raw game records, summary statistics, example replay, and the separate Expert-engine pilot, illustrated-game verification, and figure-generation scripts. The archive also includes the browser game and runnable JavaScript agents for all six fixed levels and Wizard. The supplementary audit directory contains all 48 move logs, the three-ply verifier, per-position results and browser-agent diagnostics. Generative AI tools assisted with software implementation, analysis, and manuscript preparation. The experimental claims are limited to the reported implementation and data.

\clearpage
\appendix
\captionsetup{hypcap=false}
\section{Illustrated tactical examples}\label{app:examples}
\subsection{Achilles Mate: a shortest possible victory}
We call the following three-move knight checkmate \emph{Achilles Mate}, after Achilles, the warrior whose name is assigned to the White knight starting on b1 in the proposed Homeric cast (Appendix~\ref{app:homericcast}). It is a KissChess analogue of a short opening trap: White moves only one knight, while Black makes two innocuous pawn moves.

\begin{center}
\includegraphics[width=.98\linewidth]{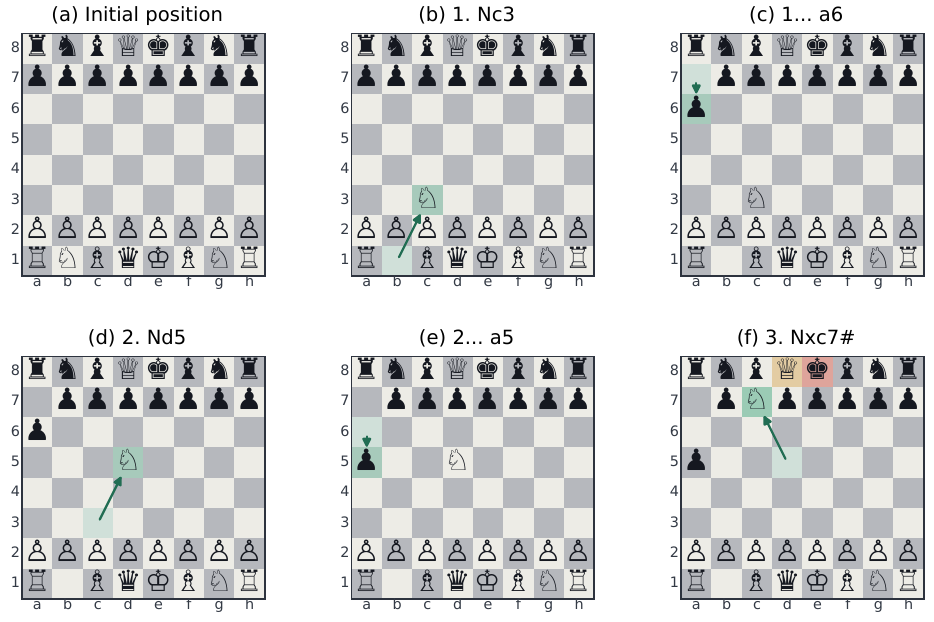}
\captionof{figure}{The complete Achilles Mate game from the initial position: \textbf{1. Nc3 a6 2. Nd5 a5 3. Nxc7\#}. Panels (a)--(f) show the initial arrangement and position after every ply. Arrows mark the latest move; in (f), the checked king is red, the winning knight green, and the invulnerable White queen on d8 gold.}
\label{fig:achilles}
\end{center}

\paragraph{Why it works.} The knight on c7 checks the Black king on e8. Black's own pieces occupy d7, e7, f7, and f8; White's invulnerable queen occupies d8. The knight's check cannot be interposed against, and no Black piece can capture the knight. In the corresponding orthodox position Black's queen on d8 could instead capture it. This is a form of smothered mate enabled by the exchanged queens.

\paragraph{Minimality and defence.} We enumerated every legal move sequence through four plies from the initial position, without transposition deduplication: 20, 404, 8,722, and 189,457 sequences at depths one through four, respectively, in each rule set. None ended in checkmate or Kissmate. The five-ply sequence in Figure~\ref{fig:achilles} is a legal checkmate under both rules, so five plies is the minimum possible game length for a win. This is not a forced win: after 1.~Nc3 a6 2.~Nd5, thirteen of Black's eighteen legal replies permit immediate Nc7\# or Nxc7\#. The five avoiding replies are d6, e6, e5, f6, and f5. The enumeration and replay can be reproduced with \texttt{anc/verify\_illustrated\_examples.mjs}.

\clearpage
\subsection{Distinct mechanisms in Expert self-play}\label{app:expert}
The following examples are deliberately selected illustrative trajectories from the fixed sixteen-game higher-budget pilot, not independent statistical evidence. Each terminal position and the cited intermediate positions were replayed from the initial setup and checked against the engine's legal moves and recorded game outcome. All moves of each full game are available in the ancillary files.

\begin{center}
\includegraphics[width=.98\linewidth]{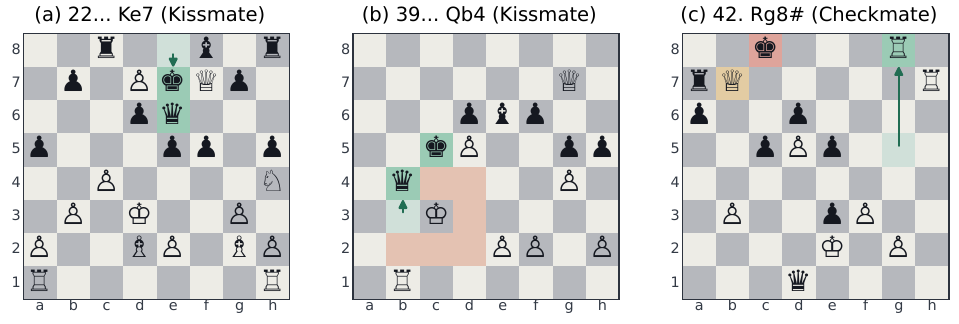}
\captionof{figure}{Three contrasting Expert-bot endings. Green denotes the winning royal pair or checking piece; red marks a checkmated king. In (b), the peach area is the White king's captivity zone. In (c), the White queen on b7 (gold) is a permanent blocker.}
\label{fig:expertendings}
\end{center}
\noindent\textbf{(a) King-led reunion at a material deficit.} In First Square (seed 2026122303), Black wins on ply 44 with 22...Ke7, joining the Black queen on e6 despite being six pawn-equivalents behind.\par\smallskip
\noindent\textbf{(b) Winning without release.} The same seed under Continuous entry reaches a different ending on ply 78: 39...Qb4 reunites the Black queen with the Black king on c5. The queen has never escaped captivity and remains within the White king's zone; Black wins three pawn-equivalents behind.\par\smallskip
\noindent\textbf{(c) Checkmate while both queens are captive.} Continuous (seed 2026122305) ends with 42.Rg8\# on ply 83. The captive White queen on b7 blocks an escape square, the rook on g8 gives check, and the rook on h7 covers other escape squares along the seventh rank. No reunion occurs.

\begin{center}
\includegraphics[width=.98\linewidth]{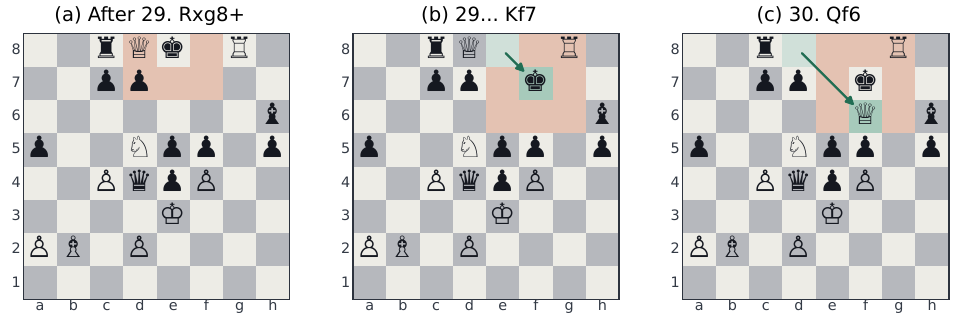}
\captionof{figure}{Release and immediate recapture in an actual Continuous-rule game (seed 2026122301). The shading follows the Black king's zone. White's queen is captive on d8 in (a), free in (b), and captive again on f6 in (c). The White rook on g8 forces a response to check in (a).}
\label{fig:reentryexample}
\end{center}
\noindent\textbf{Dynamic captivity in practice.} After 29.Rxg8+, Black plays 29...Kf7, releasing the White queen on d8. White then plays 30.Qf6, entering the new zone through e7. Under First Square, Qd8--e7 would be legal but Qd8--f6 would not. This is an observed instance of the extra entry move, distinct from moving two squares while already captive. Black eventually wins by Kissmate on ply 68. The paired game histories and exact snapshots are included in \texttt{anc/expert\_pilot} and \texttt{anc/illustrated\_examples.json}.

\clearpage
\subsection{Tactical motifs}\label{app:motifs}
The two victory objectives and the invulnerability of queens generate distinctive forms of tactical play. The following named motifs are illustrated by selected complete game histories: two from the fixed Expert pilot and four from a subsequent, unfinished Expert campaign. These illustrations overlap with the Expert records and should not be counted as additional games.

\begin{center}
\includegraphics[width=.94\linewidth]{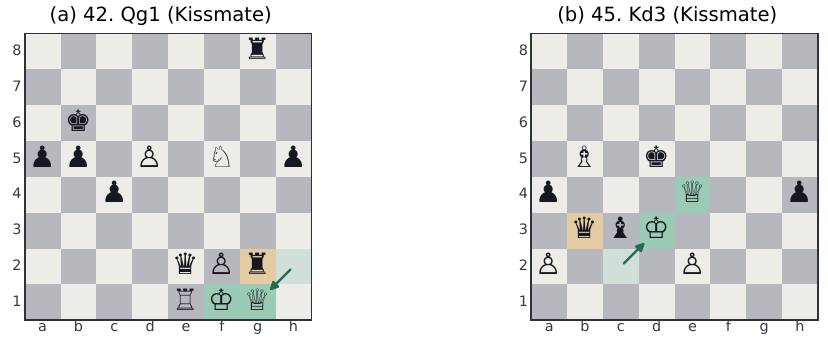}
\captionof{figure}{(a) The White queen reunites with its king on a square geometrically attacked by the Black rook (gold). (b) White reunites with its captive queen (green) while simultaneously releasing the Black queen (gold). Both positions terminate immediately.}
\label{fig:tacticalmotifs}
\end{center}
\noindent\textbf{Immortal Queen.} In First Square (seed 2026122308), 41.Qh2 Rxg2 42.Qg1 wins. The rook on g2 geometrically attacks g1, but cannot capture the queen. White wins with 10 conventional material points against 14. A queen can traverse or finish on attacked squares provided that its own king remains safe.

\smallskip\noindent\textbf{Last-Minute Liberation.} In Continuous (seed 2026122306), 44.Rxc3 Bxc3 45.Kd3 wins by joining the White queen on e4, even as the king's departure releases the Black queen on b3. Immediate victory makes the release harmless.

\smallskip\noindent\textbf{Trojan Shield, Forced Liberation, and Royal Sandwich.} A queen can act as an indestructible blocker, including against its own side (Figure~\ref{fig:expertendings}c). A checking move can induce king displacement and thereby release a queen (Figure~\ref{fig:reentryexample}). A captive queen can also occupy a square adjacent to both kings and win without escaping (Figure~\ref{fig:expertendings}b). We reserve the term \emph{Captivity Zugzwang} for a candidate motif in which every legal move worsens a side's royal containment or defense; no verified example is claimed here.

\begin{center}
\includegraphics[width=.98\linewidth]{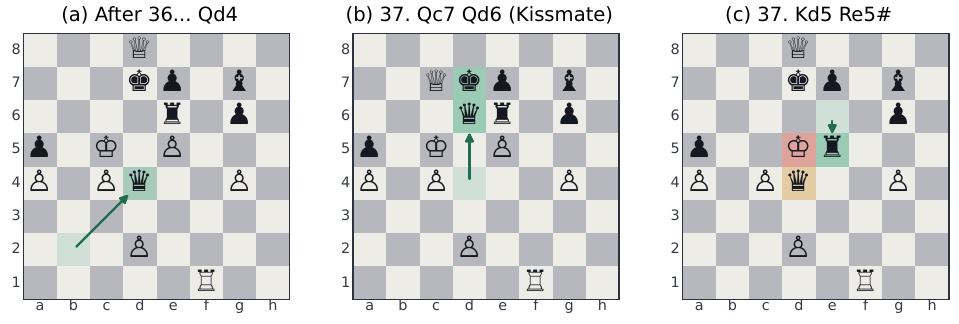}
\captionof{figure}{A verified dual threat (First Square, seed 2026122320). (a) After 36...Qd4; (b) the actual 37.Qc7 Qd6 Kissmate; (c) the alternative defense 37.Kd5 permits 37...Re5\#, with the Black queen on d4 blocking an escape square.}
\label{fig:dualthreat}
\end{center}
\noindent\textbf{Dual Threat.} In Figure~\ref{fig:dualthreat}, exhaustive enumeration of all 21 legal White replies after 36...Qd4 shows that 20 permit an immediate Kissmate. The unique reply avoiding that outcome, 37.Kd5, instead permits immediate rook checkmate. Thus Black has a forced win on the next turn regardless of White's defense. This is stronger than merely having two alternative threats: defending against one objective concedes the other.

\clearpage
\subsection{Reunion sacrifices and extreme material deficits}\label{app:sacrifices}
Material is not itself a victory condition. In the following actual Expert games, conventional material is counted with $P=1$, $N=B=3$, $R=5$; the always-present kings and peaceful queens are excluded from both the point totals and the piece counts.

\begin{center}
\includegraphics[width=.98\linewidth]{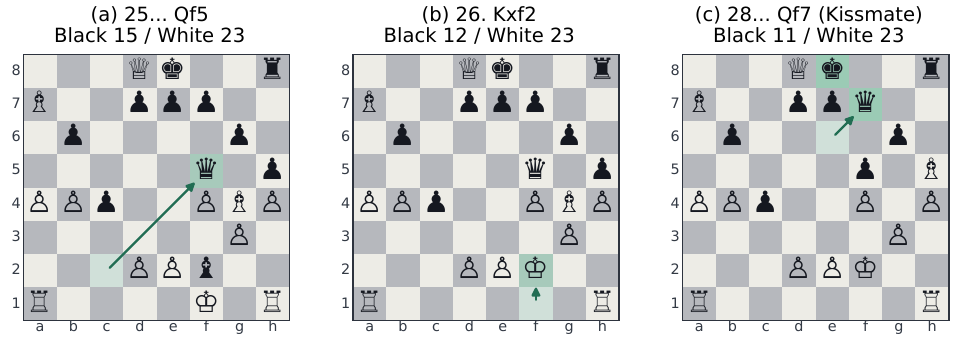}
\captionof{figure}{Reunion sacrifice with a 12-point final deficit (First Square, seed 2026122318). Black prioritizes the queen's return as White captures material. The final move joins the Black king on e8.}
\label{fig:sacrifice}
\end{center}
\noindent\textbf{A 12-point comeback.} After White captures a knight with 25.Bxg4, Black plays 25...Qf5 instead of making a capture. The continuation is
\[
26.\,\mathrm{Kxf2\ Qe6}\quad 27.\,\mathrm{Bf3\ f5}\quad 28.\,\mathrm{Bxh5\ Qf7}\quad\text{(Kissmate).}
\]
White takes a bishop on f2 and a pawn on h5 while Black advances the free queen. Black wins with 11 points against 23, and seven non-royal pieces against eleven. More importantly, bounded exhaustive adversarial search establishes that the position after 25...Qf5 is a forced Black win within six plies, regardless of White's replies.

\begin{center}
\includegraphics[width=.98\linewidth]{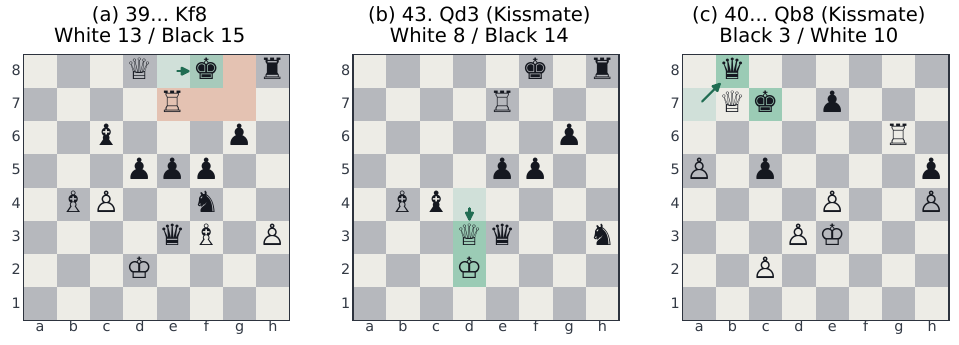}
\captionof{figure}{Sparse winners. (a)--(b) White's queen is released by 39...Kf8 and reunites on d3 four moves later (Continuous, seed 2026122317). (c) Black wins with just three pawns besides the royal pair (Continuous, seed 2026122311).}
\label{fig:sparsevictories}
\end{center}
\noindent\textbf{Two pieces against six.} After 39.Re7+ Kf8, White plays 40.Bxd5 Bxd5 41.Qb6 Bxc4 42.Qd4 Nxh3 43.Qd3, winning by Kissmate. White has surrendered a bishop and two pawns in the sequence and ends with only a rook and bishop (8 points), versus six Black non-royal pieces (14 points). From the position after 39...Kf8, bounded adversarial search verifies a forced White win within seven plies.

\smallskip\noindent\textbf{Three pawns against a rook and five pawns.} In another game, Black's queen returns to b8, next to its king on c7, with 40...Qb8. Black wins despite having only three points of conventional material against White's ten. The peaceful queen's ability to survive independently of material is central to this ending.

\smallskip\noindent\textbf{Verification.} Full replays, board snapshots, and executable verification are included in the ancillary files (\texttt{anc/verify\_tactical\_motifs.mjs}). The bounded proofs enumerate legal moves with both victory conditions and historical draw adjudication; they certify wins from the cited positions, not necessarily Kissmates against every defense, or forced wins from the initial setup. These examples establish tactical possibilities, not their prevalence or the intent of the bots.

\clearpage
\subsection{A Homeric cast for themed play}\label{app:homericcast}

If KissChess is produced commercially, implemented in themed digital editions, or adopted for organized contests, the pieces could carry optional names inspired by Homer's \emph{Iliad} and \emph{Odyssey}. Two alternative casts are proposed in Table~\ref{tab:homericcast}. The preferred concept is \emph{Greek versus Greek}: Odysseus and Penelope represent one royal pair, while Menelaus and Helena (Helen of Troy) represent the other. Both Kissmates thus symbolize the reunion of spouses separated by the Trojan War. A second concept is \emph{Greek versus Trojan}, in which Black represents Troy and Paris replaces Menelaus. These are playful literary adaptations, not reconstructions of the epics or assertions that the Achaean heroes fought each other.

\begin{table}[!ht]
\centering
\caption{Illustrative candidate rosters for future themed editions. White's roster is shared by both concepts, except that Agamemnon may replace Patroclus in the Greek--Trojan edition. Listed squares refer to the initial position; the queens start on opposite sides.}
\label{tab:homericcast}
\begin{tabularx}{\linewidth}{@{}ll>{\raggedright\arraybackslash}X>{\raggedright\arraybackslash}X>{\raggedright\arraybackslash}X@{}}
\toprule
Piece & Start (W/B) & White: Achaeans & Black: Achaeans & Black: Trojans \\
\midrule
King & e1/e8 & Odysseus & Menelaus & Paris \\
Queen & d8/d1 & Penelope & Helena & Helena \\
Rook & a1/a8 & Patroclus & Agamemnon & Hector \\
Rook & h1/h8 & Ajax & Idomeneus & Sarpedon \\
Knight & b1/b8 & Achilles & Antilochus & Aeneas \\
Knight & g1/g8 & Diomedes & Philoctetes & Troilus \\
Bishop & c1/c8 & Athena & Hera & Cassandra \\
Bishop & f1/f8 & Tiresias & Calchas & Apollo \\
Pawns & a2--h2/a7--h7 & Ithacan allies & Spartan allies & Trojan warriors \\
\bottomrule
\end{tabularx}
\end{table}

\paragraph{Literary design and additional candidates.}
Agamemnon, Ajax, and Hector are natural rook candidates, evoking command and strength. Achilles, Diomedes, and Aeneas suit the knight's distinctive tactical role, while Athena, Hera, Tiresias, Calchas, Apollo, and Cassandra represent divine guidance, wisdom, or prophecy. Hera, who names Sparta among her favorite cities in the \emph{Iliad} (Book IV), provides a natural counterpart to Athena. Other possible names for ordinary pieces include Nestor, Telemachus, Epeius, Eumaeus, Philoetius, and the Trojan heroes Deiphobus and Polydamas. Further royal-pair candidates for a Trojan theme could include Hector--Andromache or Priam--Hecuba. The list is deliberately non-exhaustive.

\paragraph{Themed outcomes.}
A White Kissmate may be announced as \emph{The Homecoming of Odysseus}. A Black Kissmate may be announced as \emph{The Reunion of Menelaus and Helena} in the Greek--Greek theme, or \emph{The Reunion of Paris and Helena} in the Greek--Trojan theme. The previously defined Achilles Mate and other tactical motifs can retain their names in commentary and themed contests.

\paragraph{Community choice.}
The rosters are suggestions, not official names. In a future version of the game, players could nominate additional characters and vote on their preferred theme, royal pairings, and individual piece names. The winning selections could inform an official themed edition while allowing optional alternative casts or ordinary chess symbols. No particular poll mechanism or outcome is assumed here.

\paragraph{Tournament and interface compatibility.}
All names are purely cosmetic and optional. Standard piece symbols, algebraic notation, legal moves, captivity rules, pawn-promotion choices, and both victory conditions remain unchanged. Named starting pieces retain their identities when moving; promoted pawns can use the ordinary title of their new piece type. Digital editions could display character names alongside conventional symbols. A tournament can use exactly the same rules and game records whether or not a theme is enabled.

\end{document}